\documentclass[10pt,letterpaper]{article}
\usepackage{cite}
\usepackage{booktabs}
\usepackage{multirow}
\usepackage{amsmath,amssymb,amsfonts}
\usepackage{algorithmic}
\usepackage{graphicx}
\usepackage{textcomp}
\usepackage{xcolor}
\usepackage{adjustbox}
\usepackage{algorithm}

\newcommand{\errval}[1]{%
  \scalebox{0.88}[1.0]{$\pm#1$}%
}
\newcommand{\rval}[2]{%
  \ensuremath{#1_{\errval{#2}}}%
}
\newcommand{\bestval}[2]{%
  \ensuremath{\mathbf{#1}_{\errval{#2}}}%
}

\usepackage[hidelinks]{hyperref}
\hypersetup{
    pdftitle={Predicting Missing Link Weights in Dynamically Weighted Directed Networks via Bilinear-Coupled Nonlinear Tensor Factorization},
    pdfauthor={Dengqi Huang and Hao Wu}
}

\begin{document}

\title{Predicting Missing Link Weights in Dynamically Weighted  Directed Networks via Bilinear-Coupled Nonlinear Tensor Factorization}
\author{Dengqi Huang and Hao Wu\thanks{College of Computer and Information Science, Southwest University, Chongqing, China. Emails: 2654924089@qq.com and haowuf@swu.edu.cn. Corresponding author: Hao Wu.}}

\date{}
\maketitle
\thispagestyle{empty}
\begin{abstract}
Dynamically weighted directed networks (DWDNs) characterize time-varying systems such as Internet of Things and cryptocurrency transaction networks, where a directed link with an associated weight represents a specific interaction between two entities. However, many link weights remain unobserved because of practical constraints, making missing link weight prediction essential. Although Latent Factorization of Tensors (LFT) has proven effective for this task, existing LFT-based approaches either rely on predefined multilinear interactions, limiting the flexible characterization of complex latent-factor relationships, or employ neural architectures that mix latent components and obscure their distinctive interaction patterns. Motivated by these limitations, we develop a Bilinear-Coupling-Enhanced Nonlinear Latent Factorization of Tensors (BCNLFT) model. It employs a Bilinear-Coupled Quadratic Interaction (BCQI) module to capture component-specific second-order relationships and a Latent Component-Wise Shared Nonlinear Mapping (LC-SNM) module to transform individual component features using shared parameters. Results on four real-world DWDN datasets show that BCNLFT predicts missing directed link weights more accurately than the comparison models.
\end{abstract}

\begin{quote}\small\textbf{Keywords:} 
dynamically weighted directed network (DWDN), high-dimensional and incomplete (HDI)
tensor, latent factorization of tensors (LFT), bilinear coupling, missing link prediction
\end{quote}

\section{INTRODUCTION}
The rapid growth and widespread adoption of the Internet have made
dynamically weighted directed networks (DWDNs) a natural way to
represent complex systems with many entities and evolving interactions~\cite{b1,neulfot,wuCase,wuCac,ref65supp}. Examples include
Internet of Things (IoT) device interaction networks~\cite{b4} and cryptocurrency
transaction networks~\cite{crypto,b6}. Each node represents an entity,
and each directed link represents an interaction whose weight measures
its strength. Stacking snapshots chronologically yields a third-order
tensor (nodes $\times$ nodes $\times$ time slots) that captures entity
behaviors and interaction patterns~\cite{b2,fangMtnt,fangMntd,ref20supp}.
Privacy constraints, task requirements, and limited data collection
leave interactions unobserved, making the tensor high-dimensional and
incomplete (HDI)~\cite{wang2026bntrf,flft,masant}. Predicting missing
link weights helps recover network relationships and supports
analysis, management, and decision-making~\cite{b14,gtcn}.
Related applications include traffic pattern discovery~\cite{yang2026traffic,ref15supp,ref16supp,ref17supp,ref34supp}
and latent modeling of sparse user interactions~\cite{hu2025parallel,rsnmf,huAmp,huHds,ref63supp,ref80supp,ref81supp}.
In human mobility prediction, individual and group trajectories have been combined to address sparse location histories~\cite{liGroupTrajectory}, while features extracted from stay points have been used to predict the next location~\cite{liStayPoint}.
For time series forecasting, visibility graphs have been used to derive node similarities through link prediction~\cite{maoComplexNetwork} and to learn attention-based graph representations~\cite{maoVisibilityAttention}.

Previous studies have demonstrated the effectiveness of Latent
Factorization of Tensors (LFT) in extracting compact latent
representations from the observed entries of HDI
tensors~\cite{b16,b17,b19,wuHyper,ref6supp,ref69supp}.
\cite{b1} proposed a nonnegative canonical polyadic (CP)-based LFT
model for representing large-scale DWDNs, while \cite{b21,b22}
improved its generalization ability through diversified and
fine-grained regularization schemes. More recently, \cite{b23}
combined fuzzy inference with Nesterov acceleration to improve
optimization efficiency, whereas \cite{b24} incorporated temporal
relations into nonnegative LFT for dynamic graph representation.
Beyond CP factorization,
\cite{b14} proposed a tensor-ring model for dynamic network link
prediction, \cite{b25,b26,ref39supp} developed Tucker-based structures to
model more latent-feature combinations, and \cite{b27} incorporated
convolutional bias into LFT. Nevertheless, these models mainly rely
on predefined multilinear interactions~\cite{ref89supp}. To capture nonlinear
relationships~\cite{ref18supp,ref72supp,ref90supp}, \cite{b28} proposed a neural CP-based LFT model,
\cite{b29} jointly transformed latent factors using convolutional
neural networks, and \cite{b30} employed multilayer convolutions to
model interactions among tensor-ring factors. Furthermore,
\cite{b31} developed a component-wise causal convolutional network,
while \cite{b32} separately mapped each latent component using an
independently parameterized neural network. Despite their
effectiveness, the joint transformations in \cite{b29,b30} may
entangle different latent components, whereas a separate network
for each component in \cite{b32} increases parameter complexity.
Moreover, explicit second-order interactions within individual
latent components remain insufficiently explored.

To overcome these limitations, this study introduces a Bilinear-Coupling-Enhanced Nonlinear Latent Factorization of Tensors (BCNLFT) model designed to predict missing links in DWDNs. It comprises a Bilinear-Coupled Quadratic Interaction (BCQI) module and a Latent Component-Wise Shared Nonlinear Mapping (LC-SNM) module. BCNLFT explicitly models second-order relationships within individual latent components and then performs component-wise nonlinear transformation using shared neural parameters. The main contributions are as follows:

\begin{itemize}

\item \textbf{A BCQI module.} It explicitly models
component-specific second-order interactions among the sending,
receiving, and temporal latent factors.

\item \textbf{An LC-SNM module.} It performs nonlinear mapping
for each latent component with shared parameters, thereby
enhancing representation ability without excessive parameter
growth.

\item \textbf{Extensive experimental evaluation.} Results from four real-world DWDNs show that BCNLFT yields lower prediction errors than the other advanced models used for comparison.

\end{itemize}

Section 2 gives the preliminaries, Section 3 presents BCNLFT,
Section 4 compares it with competing models, and Section 5 concludes
and discusses future work.

\section{PRELIMINARIES}

\subsection{Notation}

Throughout this paper, tensors use bold upright uppercase letters (e.g., $\mathbf{Y}$, $\mathbf{W}$), matrices use upright uppercase letters (e.g., $\mathrm{U}$, $\mathrm{W}_{r}$), vectors use bold italic lowercase letters (e.g., $\boldsymbol{u}_{i}$, $\boldsymbol{x}_{ijk}^{(r)}$), and scalars use italic lowercase letters (e.g., $y_{ijk}$, $u_{ir}$). Index sets use italic uppercase or Greek letters (e.g., $I$, $\Lambda$). Here, $y_{ijk}$ and $u_{ir}$ represent the $(i,j,k)$-th and $(i,r)$-th entries of $\mathbf{Y}$ and $\mathrm{U}$, respectively, while $\mathrm{W}_{r}$ represents the $r$-th matrix slice of $\mathbf{W}$. The symbols $|\cdot|$ and $\|\cdot\|_{\mathrm{F}}$ indicate set cardinality and the Frobenius norm, respectively.

\subsection{Problem Formulation}

Let $\mathrm{G}=\{\mathrm{G}_{k}\mid k\in K\}$ denote a DWDN
composed of successive network snapshots, where
$\mathrm{G}_{k}=(V,E_{k},w_{k})$ represents the network at time
slice $k$. Here, $V$ is the node set, $E_{k}$ is the set of directed
links, and $w_{k}$ assigns a weight to each link in $E_{k}$. Stacking these snapshots in temporal order yields a third-order tensor representation of the DWDN, $\mathbf{Y}\in\mathbb{R}^{|I|\times|J|\times|K|}$, where $I$, $J$, and $K$ index sending nodes, receiving nodes, and time slices, respectively. The entry $y_{ijk}$ gives the weight of the directed link from node $i\in I$ to node $j\in J$ at time slice $k\in K$.

In practical applications, only a small proportion of the link
weights in $\mathbf{Y}$ can be observed~\cite{chenAptwd,ref33supp}. Let $\Lambda$ index the observed entries and $\Gamma$ the unobserved entries.
For large tensor dimensions and $|\Lambda|\ll|\Gamma|$, $\mathbf{Y}$ is considered a third-order high-dimensional and incomplete (HDI) tensor. Given the observed
entries indexed by $\Lambda$, missing link weight prediction in DWDNs~\cite{zengFinl,ref67supp}
aims to learn a
parameterized function $f(i,j,k;\Theta)$ and predict each missing
link weight as $\widehat{y}_{ijk}=f(i,j,k;\Theta)$ for
$(i,j,k)\in\Gamma$, where $\widehat{y}_{ijk}$ denotes the predicted
weight and $\Theta$ is the set of trainable model parameters.

\subsection{Latent Factorization of Tensors}

\begin{figure}[!htb]
    \centering
    \includegraphics[width=0.66\linewidth]{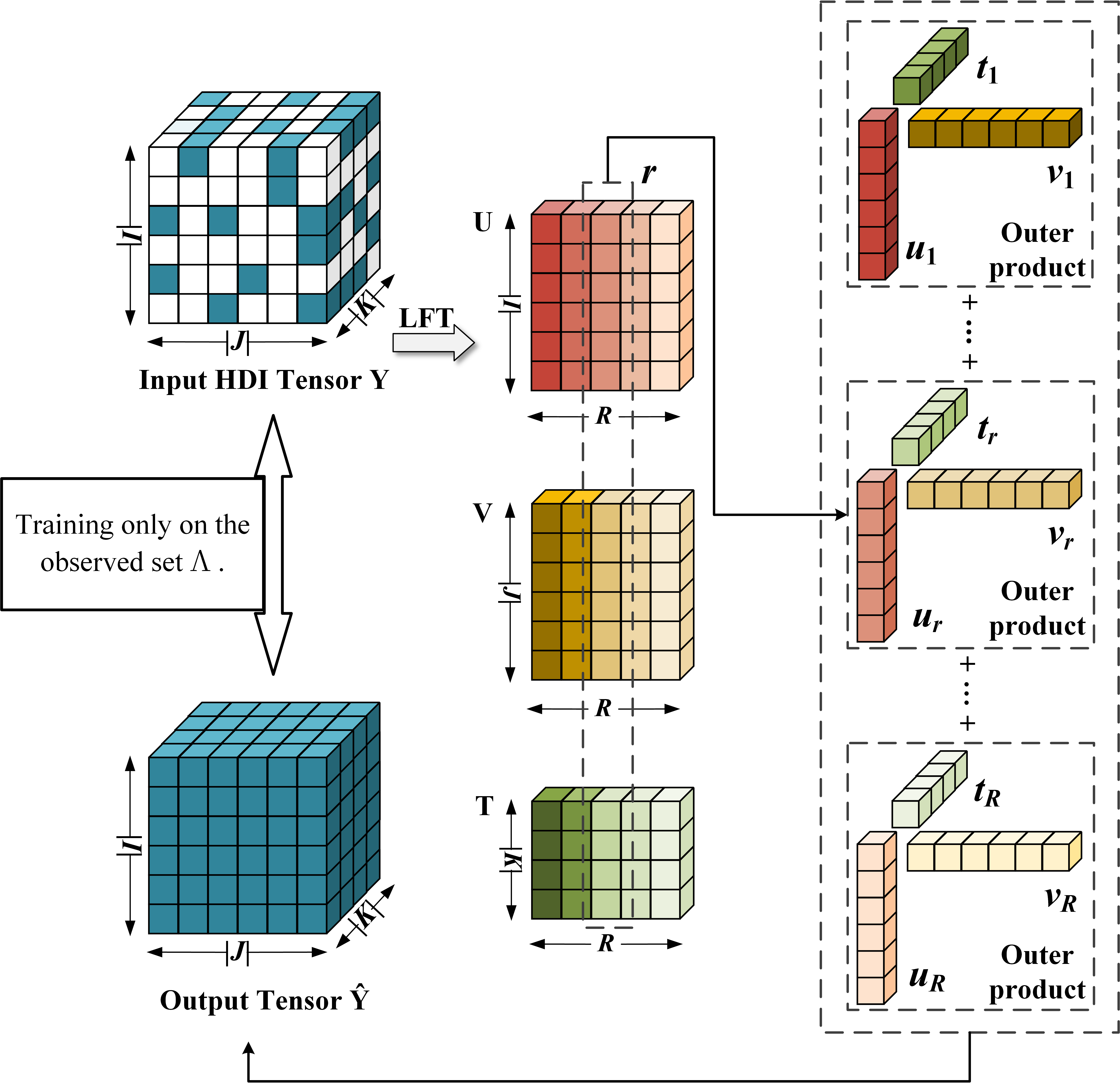}
    \caption{Illustration of traditional linear CP-based LFT for an HDI tensor.}
    \label{fig:lft}
\end{figure}

Latent Factorization of Tensors (LFT) represents an HDI tensor
using compact latent factors~\cite{neutucf,chenMomentum,wuBattery,ref21supp,ref62supp,ref66supp}. Fig.~\ref{fig:lft} illustrates traditional linear CP-based LFT. Based on the CP factorization principle~\cite{liuHpcsf,heSurvey,ref75supp}, $\mathbf{Y}$ is represented by three factor matrices, $\mathrm{U}\in\mathbb{R}^{|I|\times R}$, $\mathrm{V}\in\mathbb{R}^{|J|\times R}$, and $\mathrm{T}\in\mathbb{R}^{|K|\times R}$, with latent dimension $R$. The tensor is reconstructed as:
\begin{equation}
\widehat{\mathbf{Y}}
=
\sum_{r=1}^{R}
\boldsymbol{u}_{r}
\circ
\boldsymbol{v}_{r}
\circ
\boldsymbol{t}_{r},
\label{eq:lft_tensor}
\end{equation}
where $\circ$ represents the vector outer product, and $\boldsymbol{u}_{r}$, $\boldsymbol{v}_{r}$, and $\boldsymbol{t}_{r}$ correspond to the $r$-th columns of $\mathrm{U}$, $\mathrm{V}$, and $\mathrm{T}$, respectively.

The element-level reconstruction is expressed by the generalized
inner product and its summation form as:
\begin{equation}
\widehat{y}_{ijk}
=
\left\langle
\boldsymbol{u}_{i},
\boldsymbol{v}_{j},
\boldsymbol{t}_{k}
\right\rangle
=
\sum_{r=1}^{R}u_{ir}v_{jr}t_{kr},
\label{eq:lft_entry}
\end{equation}
where $\boldsymbol{u}_{i}$, $\boldsymbol{v}_{j}$, and
$\boldsymbol{t}_{k}$ are the corresponding row latent vectors, and
$u_{ir}$, $v_{jr}$, and $t_{kr}$ denote their $r$-th elements.

The discrepancy between observed and predicted entries is typically quantified using Euclidean distance. Since
$\mathbf{Y}$ is HDI, the LFT objective is defined only over the
observed index set $\Lambda$~\cite{ref28supp,ref91supp} as:
\begin{equation}
\varepsilon
=
\frac{1}{2}
\sum_{(i,j,k)\in\Lambda}
\left(
y_{ijk}
-
\sum_{r=1}^{R}u_{ir}v_{jr}t_{kr}
\right)^{2},
\label{eq:lft_objective}
\end{equation}
where $\varepsilon$ denotes the reconstruction loss on the observed
entries.

\section{BCNLFT MODEL}
\begin{figure}[htbp]
    \centering
    \includegraphics[
        width=\textwidth,
        trim=2pt 2pt 2pt 2pt,
        clip
    ]{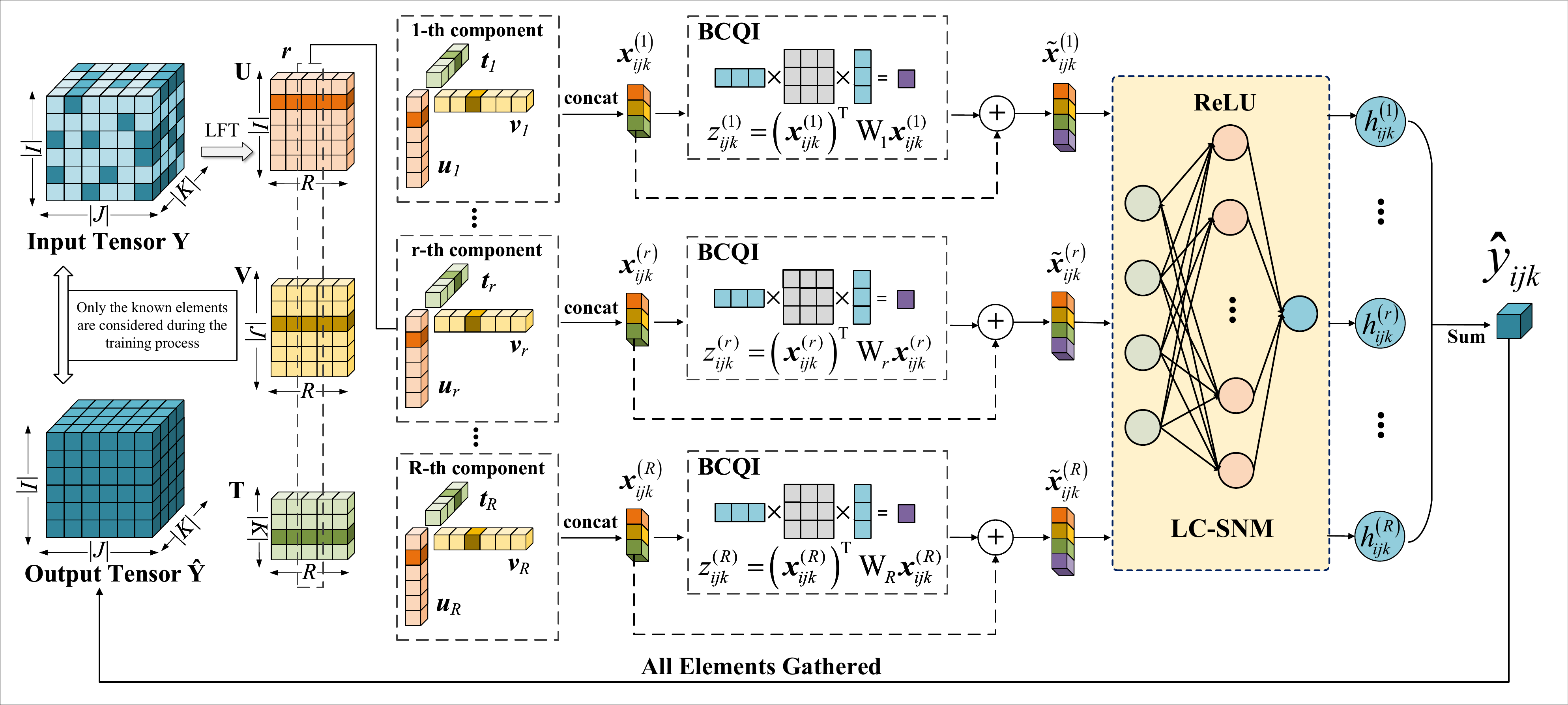}
    \caption{Overall architecture of the proposed BCNLFT model.}
    \label{fig:bcnlft}
\end{figure}

Existing LFT-based methods either rely on predefined multilinear
interactions or introduce neural transformations to enhance their
representation ability~\cite{zhangPlft,ref10supp,ref86supp}. The former cannot flexibly characterize
complex relationships among latent factors, while the latter may
either entangle different latent components through joint
transformation or incur considerable parameter overhead by assigning
an independent network to each component. Moreover, explicit
second-order interactions within individual latent components remain
insufficiently explored. We develop BCNLFT to address these limitations and present its overall architecture in Fig.~\ref{fig:bcnlft}.

Following the LFT framework, the input tensor $\mathbf{Y}$ is
represented by three trainable latent factor matrices $\mathrm{U}$,
$\mathrm{V}$, and $\mathrm{T}$, which are subsequently
learned from the observed entries in $\Lambda$. For a target entry
$(i,j,k)$, the corresponding latent vectors
$\boldsymbol{u}_{i}$, $\boldsymbol{v}_{j}$, and
$\boldsymbol{t}_{k}$ are retrieved as model inputs. BCNLFT models quadratic interactions within each latent component before applying a shared nonlinear mapping to the resulting augmented features. Finally, the transformed component contributions are summed
to obtain $\widehat{y}_{ijk}$. The two principal modules are detailed
in the following subsections.

\subsection{Bilinear-Coupled Quadratic Interaction}

The generalized inner product adopts a fixed multiplication among
the three latent factors within each component, making it difficult
to adaptively distinguish their individual effects and pairwise
relationships. To provide a more flexible interaction structure,
BCQI assigns a learnable quadratic form to each latent component.

For the $r$-th latent component of entry $(i,j,k)$, the corresponding
factors are organized into a component vector as:
\begin{equation}
\boldsymbol{x}_{ijk}^{(r)}
=
\left[
u_{ir},\,
v_{jr},\,
t_{kr}
\right]^{\mathsf{T}},
\label{eq:component_vector}
\end{equation}
where $\boldsymbol{x}_{ijk}^{(r)}\in\mathbb{R}^{3}$, and
$u_{ir}$, $v_{jr}$, and $t_{kr}$ are the $r$-th elements of
$\boldsymbol{u}_{i}$, $\boldsymbol{v}_{j}$, and
$\boldsymbol{t}_{k}$, respectively.

BCQI introduces a learnable parameter tensor
$\mathbf{W}\in\mathbb{R}^{R\times3\times3}$, whose $r$-th slice
$\mathrm{W}_{r}\in\mathbb{R}^{3\times3}$ describes the interaction
structure of the $r$-th latent component. The corresponding quadratic
interaction feature is calculated as:
\begin{equation}
z_{ijk}^{(r)}
=
{\boldsymbol{x}_{ijk}^{(r)}}^{\mathsf{T}}
\mathrm{W}_{r}
\boldsymbol{x}_{ijk}^{(r)},
\label{eq:quadratic_interaction}
\end{equation}
where $z_{ijk}^{(r)}\in\mathbb{R}$ denotes the resulting quadratic
interaction feature.

The quadratic form can be further expanded as:
\begin{equation}
\begin{aligned}
z_{ijk}^{(r)}
={}&w_{r,11}u_{ir}^{2}+w_{r,22}v_{jr}^{2}
+w_{r,33}t_{kr}^{2}\\
&+(w_{r,12}+w_{r,21})u_{ir}v_{jr}
 +(w_{r,13}+w_{r,31})u_{ir}t_{kr}\\
&+(w_{r,23}+w_{r,32})v_{jr}t_{kr}.
\end{aligned}
\label{eq:quadratic_expansion}
\end{equation}
where $w_{r,pq}$ denotes the $(p,q)$-th element of
$\mathrm{W}_{r}$, with $p,q\in\{1,2,3\}$. The first three terms
represent the individual quadratic effects, while the remaining terms
capture pairwise second-order interactions among the three latent
factors. Thus, each latent component can learn its own interaction
structure through the corresponding matrix $\mathrm{W}_{r}$.

\subsection{Latent Component-Wise Shared Nonlinear Mapping}

Although BCQI explicitly extracts quadratic relationships, the
quadratic form alone may be insufficient to represent more complex
mappings from latent factors to reconstructed values. Therefore,
LC-SNM combines the original factors with the quadratic interaction
feature and performs a nonlinear transformation within each latent
component.

The augmented feature of the $r$-th component is constructed as:
\begin{equation}
\widetilde{\boldsymbol{x}}_{ijk}^{(r)}
=
\left[
u_{ir},\,
v_{jr},\,
t_{kr},\,
z_{ijk}^{(r)}
\right]^{\mathsf{T}},
\label{eq:augmented_feature}
\end{equation}
where $\widetilde{\boldsymbol{x}}_{ijk}^{(r)}\in\mathbb{R}^{4}$ contains
the three original latent factors and the quadratic interaction
feature generated by BCQI.

LC-SNM processes each augmented component feature separately through
a shared two-layer nonlinear mapping. Its parameters include
$\mathrm{A}\in\mathbb{R}^{d\times4}$,
$\boldsymbol{b}\in\mathbb{R}^{d}$,
$\boldsymbol{c}\in\mathbb{R}^{d}$, and $b_o\in\mathbb{R}$. The
contribution of the $r$-th component is calculated as:
\begin{equation}
h_{ijk}^{(r)}
=
\boldsymbol{c}^{\mathsf{T}}
\operatorname{ReLU}
\left(
\mathrm{A}\widetilde{\boldsymbol{x}}_{ijk}^{(r)}
+\boldsymbol{b}
\right)
+b_o,
\label{eq:nonlinear_mapping}
\end{equation}
where $h_{ijk}^{(r)}\in\mathbb{R}$ denotes the reconstructed
contribution of the $r$-th latent component, $d$ is the hidden
dimension. In our implementation,
$d$ is generally set to $R$, allowing the mapping capacity to scale
with the latent dimension without introducing an additional width
hyperparameter.

The parameters $\mathrm{A}$, $\boldsymbol{b}$,
$\boldsymbol{c}$, and $b_o$ are shared across all $R$ latent
components. This strategy allows information from different
components to jointly optimize a consistent nonlinear mapping while
avoiding the parameter overhead of assigning an independent network
to each component. Meanwhile, separately processing each
$\widetilde{\boldsymbol{x}}_{ijk}^{(r)}$ prevents different latent
components from being prematurely mixed within the mapping.

The final prediction is obtained by summing the contributions of all
latent components as:
\begin{equation}
\widehat{y}_{ijk}
=
\sum_{r=1}^{R}h_{ijk}^{(r)},
\label{eq:prediction}
\end{equation}
where $\widehat{y}_{ijk}$ represents the predicted directed link weight corresponding to entry $(i,j,k)$.

\subsection{Learning Objective}
BCNLFT is trained end-to-end by minimizing a regularized objective
defined over the observed entries in $\Lambda$. The objective
combines the mean absolute error and the mean squared error~\cite{ref37supp,ref83supp} with
equal weights of $0.5$, together with $L_2$ regularization:
{\small
\begin{equation}
\mathcal{L}
=
\frac{1}{2|\Lambda|}
\sum_{(i,j,k)\in\Lambda}
\left[
|y_{ijk}-\widehat{y}_{ijk}|
+
(y_{ijk}-\widehat{y}_{ijk})^2
\right]
+
\frac{\lambda}{2}
\sum_{\theta\in\Theta}
\|\theta\|_{\mathrm{F}}^{2}.
\label{eq:objective}
\end{equation}
}
where $\mathcal{L}$ denotes the overall learning objective,
$|\Lambda|$ is the number of observed entries, and $\lambda$ is the
regularization coefficient. The first term averages the absolute and squared
prediction errors with equal weights over the observed entries,
while the second term constrains all trainable parameters in
$\Theta=\{\mathrm{U},\mathrm{V},\mathrm{T},\mathbf{W},
\mathrm{A},\boldsymbol{b},\boldsymbol{c},b_o\}$ to reduce
overfitting~\cite{ref88supp}. Here, $\|\cdot\|_{\mathrm{F}}$ denotes the Frobenius norm.
The absolute-error term reduces sensitivity to large residuals relative
to using squared error alone~\cite{ref92supp}, while the squared-error term retains a
stronger penalty for large prediction errors.
All trainable parameters are jointly optimized using the Adam
optimizer.

\subsection{Algorithm and Complexity Analysis}

Based on the above formulations, the learning procedure of BCNLFT is
given in Algorithm~\ref{alg:bcnlft}, which iteratively learns the
latent factors and the parameters of BCQI and LC-SNM from the observed
entry set $\Lambda$.

\begin{algorithm}[htbp]
\caption{BCNLFT model}
\label{alg:bcnlft}

\noindent\textbf{Input:} $\Lambda$, $I$, $J$, $K$, and $R$\\
\textbf{Parameter:}
$\Theta=\{\mathrm{U},\mathrm{V},\mathrm{T},\mathbf{W},
\mathrm{A},\boldsymbol{b},\boldsymbol{c},b_o\}$, $\eta$ and $\lambda$\\
\textbf{Output:} $\widehat{\mathbf{Y}}, \mathrm{U}, \mathrm{V}, \mathrm{T}$

\begin{algorithmic}[1]
\STATE Initialize all trainable parameters in $\Theta$
\STATE Set $e\leftarrow1$, $E\leftarrow1000$
\WHILE{$e\leq E$ and not converged}
    \FOR{each $y_{ijk}\in\Lambda$}
        \STATE \textbf{BCQI:} Compute $z_{ijk}^{(r)}$ using
        Eq. \eqref{eq:component_vector} and
        Eq. \eqref{eq:quadratic_interaction}
        \STATE \textbf{LC-SNM:} Obtain $h_{ijk}^{(r)}$ using
        Eq. \eqref{eq:augmented_feature} and
        Eq. \eqref{eq:nonlinear_mapping}
        \STATE \textbf{Prediction:} Generate $\widehat{y}_{ijk}$
        using Eq. \eqref{eq:prediction}
    \ENDFOR
    \STATE Calculate $\mathcal{L}$ using Eq. \eqref{eq:objective}
    \STATE Compute the gradients of $\mathcal{L}$ with respect to
    $\Theta$
    \STATE Update all parameters in $\Theta$ using Adam
    \STATE Check convergence criterion
    \STATE $e\leftarrow e+1$
\ENDWHILE
\end{algorithmic}
\end{algorithm}

The computational complexity of BCNLFT mainly consists of the
parameter initialization process $C_1$ and the training update process
$C_2$, which are given by:
\begin{equation}
\begin{aligned}
C_1={}&\Theta\bigl(
(|I|+|J|+|K|)R+9R+6d+1
\bigr),\\
C_2={}&\Theta\bigl(
E|\Lambda|(R+Rd)
\bigr),
\end{aligned}
\label{eq:complexity_components}
\end{equation}
where $E$ specifies the upper limit on training epochs. In $C_1$, the first
term corresponds to the initialization of the three latent factor
matrices, while $9R$ and $6d+1$ correspond to the parameters of BCQI
and LC-SNM, respectively. In $C_2$, the terms $R$ and $Rd$ represent
the component-wise quadratic interaction and shared nonlinear mapping,
respectively. Therefore, the overall computational complexity is:
\begin{equation}
C_{\mathrm{BCNLFT}}
= C_1 + C_2
\approx \Theta\!\left(E|\Lambda|Rd\right).
\label{eq:overall_complexity}
\end{equation}
When the hidden dimension is set to $d=R$, the resulting complexity is
approximately $\Theta(E|\Lambda|R^2)$. Thus, the computational cost
increases linearly with the number of observed entries.

The space complexity of BCNLFT is given by:
\begin{equation}
\begin{aligned}
S_{\mathrm{BCNLFT}}
={}&\Theta\!\left(
|\Lambda|+(|I|+|J|+|K|)R+9R+6d+1
\right)\\
\approx{}&\Theta\!\left(
|\Lambda|+(|I|+|J|+|K|)R
\right).
\end{aligned}
\label{eq:space_complexity}
\end{equation}
where the approximation neglects lower-order terms. Since the
nonlinear mapping parameters are shared across all latent components,
LC-SNM avoids multiplying its parameter count by $R$, thereby limiting
the storage overhead.

\section{EMPIRICAL STUDIES}

\subsection{Datasets}
We use four real-world DWDN datasets in our experiments. D1 and D2
are collected from IoT systems and record traffic exchanged among
IoT endpoints over successive time windows~\cite{b26}, while D3 and
D4 are collected from Bitcoin transaction platforms and record
timestamped weighted transfers between accounts~\cite{b6}. Table~\ref{tab:datasets} reports their statistics. For each dataset, we randomly partition the observed link weights into training ($\Omega$), validation ($\Psi$), and test ($\Phi$) sets, with respective proportions of 10\%, 20\%, and 70\%.
\begin{table}[htbp]
\centering
\caption{Details of the datasets.}
\label{tab:datasets}
\small
\renewcommand{\arraystretch}{1.05}
\setlength{\tabcolsep}{4.2pt}
\begin{adjustbox}{max width=\linewidth}
\begin{tabular}{@{}ccccc@{}}
\toprule
\textbf{Datasets} & \textbf{Nodes} & \textbf{Edges}
& \textbf{Time slots} & \textbf{Density} \\
\midrule
D1 & 128,805 & 208,894 & 580 & $2.17\mathrm{E}{-08}$ \\
D2 & 186,600 & 545,795 & 640 & $2.45\mathrm{E}{-08}$ \\
D3 & 94,831 & 46,468 & 181 & $2.86\mathrm{E}{-08}$ \\
D4 &  114,322 &  66,420 & 211 & $2.41\mathrm{E}{-08}$ \\
\bottomrule
\end{tabular}
\end{adjustbox}
\end{table}

\subsection{Evaluation Metrics}
Following prior works~\cite{b33,b34,b35}, we evaluate missing link weight
predictions on held-out test entries using root mean square error (RMSE)
and mean absolute error (MAE)~\cite{wangNilm,ref9supp,ref45supp,ref44supp}. Both metrics are defined below, with
lower values indicating smaller prediction errors:
\begin{equation}
\begin{aligned}
\mathrm{RMSE}
&=
\sqrt{
\frac{1}{|\Phi|}
\sum_{(i,j,k)\in\Phi}
\left(y_{ijk}-\widehat{y}_{ijk}\right)^2
},
\\[4pt]
\mathrm{MAE}
&=
\frac{1}{|\Phi|}
\sum_{(i,j,k)\in\Phi}
\left|y_{ijk}-\widehat{y}_{ijk}\right|.
\end{aligned}
\end{equation}

\subsection{Training Settings}
We use PyTorch to implement all models and evaluate them on an NVIDIA GeForce RTX 5090 GPU, setting the latent rank to $R=20$. BCNLFT also uses a hidden dimension of $d=R$. We use Adam and search over
$\eta\in\{10^{-1},10^{-2},10^{-3},10^{-4}\}$ and
$\lambda\in\{10^{-1},10^{-2},\ldots,10^{-9}\}$.
The reported LFT results on D3 and D4 use configurations from an
additional search over $\eta\in\{0.20,0.21,\ldots,0.30\}$ with the
same $\lambda$ grid. Training stops after 1,000 epochs or when the validation loss decreases by no more than $10^{-5}$ for two consecutive epochs. We report the mean and sample standard deviation from three runs, varying the random seed while keeping the data split fixed.

\subsection{Performance Comparison and Ablation Study}
We compare BCNLFT (M1) with three representative nonlinear tensor-based missing link prediction models and perform ablation experiments to examine the contributions of BCQI and LC-SNM. The comparison and ablation results are presented in Tables~\ref{tab:comparison_results} and \ref{tab:ablation_results}, respectively. The baseline models are as follows:

\begin{itemize}
    \item \textbf{M2}~\cite{b29}: A neural tensor model with parameter-sharing convolutional operations.
    
    \item \textbf{M3}~\cite{b30}: A tensor-ring decomposition model with multilayer convolutional neural networks.
    
    \item \textbf{M4}~\cite{b32}: A neural additive tensor decomposition model with component-wise nonlinear mappings.
\end{itemize}

The reported average reductions are computed by equally averaging the relative reductions over the corresponding dataset--baseline pairs. We draw the following conclusions from the results:

\begin{enumerate}
\item \textbf{BCNLFT consistently outperforms all comparison models in prediction accuracy.}
As reported in Table~\ref{tab:comparison_results}, M1 achieves
RMSE/MAE values of 0.2670/0.1815, 0.3047/0.2024,
0.2447/0.1583, and 0.2384/0.1500 on D1--D4, respectively.
Against M2, M3, and M4, respectively, M1 reduces RMSE/MAE
by 2.52\%/6.35\%, 2.98\%/7.91\%, and 1.84\%/6.30\% on D1;
3.05\%/9.03\%, 2.34\%/5.24\%, and 2.56\%/6.43\% on D2;
10.30\%/10.36\%, 4.49\%/2.58\%, and 4.86\%/4.70\% on D3;
and 4.72\%/7.58\%, 3.17\%/6.31\%, and 4.49\%/6.54\% on D4.
Across all dataset--baseline pairs, M1 reduces RMSE by 3.94\%
and MAE by 6.61\% on average. These consistent gains across
IoT traffic and Bitcoin transaction networks demonstrate its
effectiveness across DWDN types.

\item \textbf{Both BCQI and LC-SNM contribute to prediction
accuracy, and their combination produces the best results.}
Table~\ref{tab:ablation_results} shows that removing BCQI
(LC-SNM Only) raises RMSE and MAE on all four datasets.
Relative to LC-SNM Only, BCNLFT reduces RMSE by
0.55\%--5.47\% (2.80\% on average) and MAE by
0.44\%--6.77\% (2.91\% on average). Relative to BCQI Only,
it reduces RMSE by 4.13\%--7.83\% (5.82\% on average) and MAE
by 4.47\%--9.88\% (7.75\% on average). Both single-module
variants consistently outperform LFT, showing that each module
improves its fixed generalized inner-product reconstruction.
Together, they reduce RMSE and MAE relative to LFT by 40.01\%
and 45.20\% on average, respectively. These results support the
individual and complementary contributions of BCQI and LC-SNM
to missing link weight estimation across DWDN types.
\end{enumerate}

\begin{table}[htbp]
\centering
\caption{Performance comparison of M1--M4 across four datasets.}
\label{tab:comparison_results}
\small
\renewcommand{\arraystretch}{1.12}
\setlength{\tabcolsep}{1.8pt}

\begin{adjustbox}{width=\linewidth}
\begin{tabular}{@{}cccccc@{}}
\toprule
& \textbf{Metrics}
& \textbf{M1}
& \textbf{M2}
& \textbf{M3}
& \textbf{M4} \\
\midrule

\multirow{2}{*}{\textbf{D1}}
& \textbf{RMSE}
& \bestval{0.2670}{4.4\mathrm{E}{-4}}
& \rval{0.2739}{3.8\mathrm{E}{-3}}
& \rval{0.2752}{8.3\mathrm{E}{-4}}
& \rval{0.2720}{1.5\mathrm{E}{-3}} \\

& \textbf{MAE}
& \bestval{0.1815}{5.2\mathrm{E}{-4}}
& \rval{0.1938}{1.9\mathrm{E}{-3}}
& \rval{0.1971}{8.0\mathrm{E}{-4}}
& \rval{0.1937}{4.8\mathrm{E}{-4}} \\
\midrule

\multirow{2}{*}{\textbf{D2}}
& \textbf{RMSE}
& \bestval{0.3047}{3.8\mathrm{E}{-4}}
& \rval{0.3143}{5.4\mathrm{E}{-4}}
& \rval{0.3120}{1.5\mathrm{E}{-3}}
& \rval{0.3127}{1.9\mathrm{E}{-3}} \\

& \textbf{MAE}
& \bestval{0.2024}{2.1\mathrm{E}{-4}}
& \rval{0.2225}{1.6\mathrm{E}{-3}}
& \rval{0.2136}{6.3\mathrm{E}{-3}}
& \rval{0.2163}{1.6\mathrm{E}{-3}} \\
\midrule

\multirow{2}{*}{\textbf{D3}}
& \textbf{RMSE}
& \bestval{0.2447}{3.7\mathrm{E}{-4}}
& \rval{0.2728}{1.8\mathrm{E}{-2}}
& \rval{0.2562}{3.4\mathrm{E}{-3}}
& \rval{0.2572}{8.9\mathrm{E}{-3}} \\

& \textbf{MAE}
& \bestval{0.1583}{9.9\mathrm{E}{-4}}
& \rval{0.1766}{1.1\mathrm{E}{-2}}
& \rval{0.1625}{2.1\mathrm{E}{-3}}
& \rval{0.1661}{3.0\mathrm{E}{-3}} \\
\midrule

\multirow{2}{*}{\textbf{D4}}
& \textbf{RMSE}
& \bestval{0.2384}{5.2\mathrm{E}{-4}}
& \rval{0.2502}{5.0\mathrm{E}{-3}}
& \rval{0.2462}{1.3\mathrm{E}{-3}}
& \rval{0.2496}{9.4\mathrm{E}{-3}} \\

& \textbf{MAE}
& \bestval{0.1500}{2.6\mathrm{E}{-3}}
& \rval{0.1623}{2.6\mathrm{E}{-3}}
& \rval{0.1601}{2.8\mathrm{E}{-3}}
& \rval{0.1605}{2.0\mathrm{E}{-3}} \\
\bottomrule
\end{tabular}
\end{adjustbox}
\end{table}

\begin{table}[htbp]
\centering
\caption{Ablation results on four datasets.}
\label{tab:ablation_results}
\small
\renewcommand{\arraystretch}{1.12}
\setlength{\tabcolsep}{1.0pt}

\begin{adjustbox}{width=\linewidth}
\begin{tabular}{@{}lccccc@{}}
\toprule
& \textbf{Metrics}
& \textbf{D1}
& \textbf{D2}
& \textbf{D3}
& \textbf{D4} \\
\midrule

\multirow{2}{*}{\textbf{BCNLFT}}
& \textbf{RMSE}
& \bestval{0.2670}{4.4\mathrm{E}{-4}}
& \bestval{0.3047}{3.8\mathrm{E}{-4}}
& \bestval{0.2447}{3.7\mathrm{E}{-4}}
& \bestval{0.2384}{5.2\mathrm{E}{-4}} \\

& \textbf{MAE}
& \bestval{0.1815}{5.2\mathrm{E}{-4}}
& \bestval{0.2024}{2.1\mathrm{E}{-4}}
& \bestval{0.1583}{9.9\mathrm{E}{-4}}
& \bestval{0.1500}{2.6\mathrm{E}{-3}} \\
\midrule

\multirow{2}{*}{%
  \shortstack[l]{\textbf{LC-SNM}\\[-1pt]\textbf{Only}}}
& \textbf{RMSE}
& \rval{0.2714}{3.4\mathrm{E}{-3}}
& \rval{0.3064}{1.2\mathrm{E}{-3}}
& \rval{0.2537}{1.1\mathrm{E}{-2}}
& \rval{0.2522}{1.7\mathrm{E}{-2}} \\

& \textbf{MAE}
& \rval{0.1889}{4.8\mathrm{E}{-3}}
& \rval{0.2034}{3.8\mathrm{E}{-4}}
& \rval{0.1590}{6.3\mathrm{E}{-3}}
& \rval{0.1609}{1.2\mathrm{E}{-2}} \\
\midrule

\multirow{2}{*}{%
  \shortstack[l]{\textbf{BCQI}\\[-1pt]\textbf{Only}}}
& \textbf{RMSE}
& \rval{0.2785}{5.6\mathrm{E}{-4}}
& \rval{0.3180}{3.4\mathrm{E}{-4}}
& \rval{0.2655}{1.2\mathrm{E}{-3}}
& \rval{0.2567}{1.9\mathrm{E}{-3}} \\

& \textbf{MAE}
& \rval{0.2014}{2.2\mathrm{E}{-4}}
& \rval{0.2241}{3.1\mathrm{E}{-4}}
& \rval{0.1657}{1.4\mathrm{E}{-3}}
& \rval{0.1612}{1.1\mathrm{E}{-3}} \\
\midrule

\multirow{2}{*}{\textbf{LFT}}
& \textbf{RMSE}
& \rval{0.3658}{8.1\mathrm{E}{-4}}
& \rval{0.4245}{6.1\mathrm{E}{-3}}
& \rval{0.5252}{1.6\mathrm{E}{-2}}
& \rval{0.4905}{5.0\mathrm{E}{-4}} \\

& \textbf{MAE}
& \rval{0.2542}{6.1\mathrm{E}{-4}}
& \rval{0.2754}{4.8\mathrm{E}{-3}}
& \rval{0.4291}{1.9\mathrm{E}{-2}}
& \rval{0.4007}{1.4\mathrm{E}{-3}} \\
\bottomrule
\end{tabular}
\end{adjustbox}
\end{table}

\section{CONCLUSION}

We propose BCNLFT for missing link weight prediction in HDI DWDNs.
BCQI learns component-specific quadratic interactions among sending-node,
receiving-node, and temporal latent factors, while LC-SNM applies a shared
nonlinear mapping to each component. Together, they capture complex latent
interactions in a compact model. Across four real-world IoT traffic and Bitcoin transaction datasets, BCNLFT consistently yields lower RMSE and MAE than competing models, with ablation results supporting the effectiveness of both modules.
Future work will extend BCNLFT to jointly model temporal evolution and
spatial topological dependencies in DWDNs~\cite{ref1supp,ref24supp,ref87supp}.

\begingroup
\small
\renewcommand{\refname}{\hfill\normalfont\normalsize\textsc{References}\hfill\null}

\endgroup

\begin{thebibliography}{99}
\setlength{\itemsep}{2pt plus 1pt}
\setlength{\parskip}{0pt}


\bibitem{b1}
X. Luo, H. Wu, Z. Wang, J. Wang, and D. Meng,
``A Novel Approach to Large-Scale Dynamically Weighted Directed Network Representation,''
\emph{IEEE Transactions on Pattern Analysis and Machine Intelligence}, vol. 44, no. 12, pp. 9756--9773, 2022.

\bibitem{neulfot}
H. Wu, X. Luo, and M. C. Zhou,
``Neural Latent Factorization of Tensors for Dynamically Weighted Directed Networks Analysis,''
in \emph{Proceedings of the IEEE International Conference on Systems, Man, and Cybernetics}, Melbourne, Australia, 2021, pp. 3061--3066.

\bibitem{wuCase}
H. Wu, X. Luo, and M. C. Zhou,
``Discovering Hidden Pattern in Large-Scale Dynamically Weighted Directed Network via Latent Factorization of Tensors,''
in \emph{Proceedings of the 17th IEEE International Conference on Automation Science and Engineering}, Lyon, France, 2021, pp. 1533--1538.

\bibitem{wuCac}
H. Wu, Y. Xia, and X. Luo,
``Proportional-Integral-Derivative-Incorporated Latent Factorization of Tensors for Large-Scale Dynamic Network Analysis,''
in \emph{Proceedings of the China Automation Congress}, Beijing, China, 2021, pp. 2980--2984.

\bibitem{ref65supp}
L. Wang, Y. Huang, and H. Wu,
``Diverse Transformation-Augmented Graph Tensor Convolutional Network for Dynamic Graph Representation Learning,''
in \emph{Proceedings of the IEEE International Conference on Systems, Man, and Cybernetics}, Kuching, Malaysia, 2024, pp. 3384--3389.

\bibitem{b4}
H. Wang \emph{et al.},
``GDI: A Novel IoT Device Identification Framework via Graph Neural Network-Based Tensor Completion,''
\emph{IEEE Transactions on Services Computing}, vol. 17, no. 6, pp. 3713--3726, 2024.

\bibitem{crypto}
Y. Zhou, X. Luo, and M. C. Zhou,
``Cryptocurrency Transaction Network Embedding from Static and Dynamic Perspectives: An Overview,''
\emph{IEEE/CAA Journal of Automatica Sinica}, vol. 10, no. 5, pp. 1105--1121, 2023.

\bibitem{b6}
X. Liao, H. Wu, T. He, and X. Luo,
``A Proximal-ADMM-Incorporated Nonnegative Latent-Factorization-of-Tensors Model for Representing Dynamic Cryptocurrency Transaction Network,''
\emph{IEEE Transactions on Systems, Man, and Cybernetics: Systems}, vol. 55, no. 11, pp. 8387--8401, 2025.

\bibitem{b2}
H. Wu, X. Luo, M. C. Zhou, M. J. Rawa, K. Sedraoui, and A. Albeshri,
``A PID-Incorporated Latent Factorization of Tensors Approach to Dynamically Weighted Directed Network Analysis,''
\emph{IEEE/CAA Journal of Automatica Sinica}, vol. 9, no. 3, pp. 533--546, 2022.

\bibitem{fangMtnt}
H. Fang and H. Wu,
``Modularity and Temporal Proximity Enhanced Nonnegative Tensor Latent Factorization for Accurate Dynamic Community Detection,''
in \emph{Proceedings of the 28th European Conference on Artificial Intelligence}, Bologna, Italy, 2025, pp. 2130--2137.

\bibitem{fangMntd}
H. Fang, Q. Wang, Q. Hu, and H. Wu,
``Modularity Maximization-Incorporated Nonnegative Tensor RESCAL Decomposition for Dynamic Community Detection,''
in \emph{Proceedings of the IEEE International Conference on Systems, Man, and Cybernetics}, Kuching, Malaysia, 2024, pp. 1871--1876.

\bibitem{ref20supp}
F. Bi, T. He, Y.-S. Ong, and X. Luo,
``Discovering Spatiotemporal-Individual Coupled Features From Nonstandard Tensors - A Novel Dynamic Graph Mixer Approach,''
\emph{IEEE Transactions on Neural Networks and Learning Systems}, vol. 36, no. 11, pp. 19834--19848, 2025.

\bibitem{wang2026bntrf}
Q. Wang, H. Wu, and X. Luo,
``A Highly Accurate Approach to Dynamic Network Representation Learning Based on Biased Nonnegative Tensor Ring Factorization,''
\emph{IEEE Transactions on Network and Service Management}, vol. 23, pp. 8839--8852, 2026.

\bibitem{flft}
D. Wu, S. Zhong, Y. He, X. Luo, and X. Gao,
``Federated Latent Factorization of Tensors for Privacy-Preserving Representation Learning to Large-Scale Dynamic Weighted Directed Network,''
\emph{IEEE Transactions on Dependable and Secure Computing}, vol. 23, no. 4, pp. 8431--8446, 2026.

\bibitem{masant}
Y. Hou, P. Tang, and X. Luo,
``Multi-Aspect Self-Attending Neural Tucker Factorization for Spatiotemporal Representation Learning,''
\emph{IEEE/CAA Journal of Automatica Sinica}, vol. 13, no. 4, pp. 986--988, 2026.

\bibitem{b14}
Q. Wang and H. Wu,
``Dynamically Weighted Directed Network Link Prediction Using Tensor Ring Decomposition,''
in \emph{Proceedings of the 27th International Conference on Computer Supported Cooperative Work in Design}, Tianjin, China, 2024, pp. 2864--2869.

\bibitem{gtcn}
L. Wang, Y. Yuan, and X. Luo,
``Graph Tensor Convolutional Network,''
\emph{IEEE Transactions on Systems, Man, and Cybernetics: Systems}, vol. 56, no. 5, pp. 3008--3024, 2026.

\bibitem{yang2026traffic}
L. Yang, H. Wu, and X. Luo,
``Spatio-Temporal Pattern Discovery Methods in Traffic Data: An Overview,''
\emph{International Journal of Network Dynamics and Intelligence}, vol. 5, no. 2, Art. no. 10, 2026.

\bibitem{ref15supp}
M. Lin, J. Liu, H. Chen, X. Xu, X. Luo, and Z. Xu,
``A 3D Convolution-Incorporated Dimension Preserved Decomposition Model for Traffic Data Prediction,''
\emph{IEEE Transactions on Intelligent Transportation Systems}, vol. 26, no. 1, pp. 673--690, 2025.

\bibitem{ref16supp}
H. Yang, M. Lin, H. Chen, X. Luo, and Z. Xu,
``Latent Factor Analysis Model With Temporal Regularized Constraint for Road Traffic Data Imputation,''
\emph{IEEE Transactions on Intelligent Transportation Systems}, vol. 26, no. 1, pp. 724--741, 2025.

\bibitem{ref17supp}
H. Chen, M. Lin, L. Zhao, Z. Xu, and X. Luo,
``Fourth-Order Dimension Preserved Tensor Completion With Temporal Constraint for Missing Traffic Data Imputation,''
\emph{IEEE Transactions on Intelligent Transportation Systems}, vol. 26, no. 5, pp. 6734--6748, 2025.

\bibitem{ref34supp}
X. Xu, M. Lin, X. Luo, and Z. Xu,
``HRST-LR: A Hessian Regularization Spatio-Temporal Low Rank Algorithm for Traffic Data Imputation,''
\emph{IEEE Transactions on Intelligent Transportation Systems}, vol. 24, no. 10, pp. 11001--11017, 2023.

\bibitem{hu2025parallel}
Q. Hu, H. Wu, and X. Luo,
``A Comprehensive Review of Parallel Optimization Algorithms for High-Dimensional and Incomplete Matrix Factorization,''
\emph{IEEE/CAA Journal of Automatica Sinica}, vol. 12, no. 12, pp. 2399--2426, 2025.

\bibitem{rsnmf}
X. Luo, M. C. Zhou, Y. Xia, and Q. Zhu,
``An Efficient Non-Negative Matrix-Factorization-Based Approach to Collaborative Filtering for Recommender Systems,''
\emph{IEEE Transactions on Industrial Informatics}, vol. 10, no. 2, pp. 1273--1284, 2014.

\bibitem{huAmp}
Q. Hu, H. Wu, and X. Luo,
``An Asynchronous Multi-Stream Parallel Stochastic Gradient Descent Algorithm for Efficient Factorization of High-Dimensional and Incomplete Matrices,''
\emph{Neurocomputing}, vol. 702, Art. no. 134576, 2026.

\bibitem{huHds}
Q. Hu, H. Jia, H. Wu, and X. Luo,
``A Highly Scalable Latent-Factorization-of-Tensors Model for Large-Scale Dynamic QoS Prediction,''
\emph{IEEE Transactions on Services Computing}, 2026, doi: \href{https://doi.org/10.1109/TSC.2026.3758225}{10.1109/TSC.2026.3758225}.

\bibitem{ref63supp}
J. Long and H. Wu,
``Latent Factor Analysis Enhanced Graph Contrastive Learning for Recommendation,''
in \emph{Proceedings of the IEEE International Conference on Systems, Man, and Cybernetics}, Kuching, Malaysia, 2024, pp. 547--552.

\bibitem{ref80supp}
X. Luo, Y. Zhou, Z. Liu, and M. Zhou,
``Fast and Accurate Non-Negative Latent Factor Analysis of High-Dimensional and Sparse Matrices in Recommender Systems,''
\emph{IEEE Transactions on Knowledge and Data Engineering}, vol. 35, no. 4, pp. 3897--3911, 2023.

\bibitem{ref81supp}
X. Shi, Q. He, X. Luo, Y. Bai, and M. Shang,
``Large-Scale and Scalable Latent Factor Analysis via Distributed Alternative Stochastic Gradient Descent for Recommender Systems,''
\emph{IEEE Transactions on Big Data}, vol. 8, no. 2, pp. 420--431, 2022.

\bibitem{liGroupTrajectory}
F. Li, Q. Li, Z. Li, Z. Huang, X. Chang, and J. Xia,
``A Personal Location Prediction Method Based on Individual Trajectory and Group Trajectory,''
\emph{IEEE Access}, vol. 7, pp. 92850--92860, 2019.

\bibitem{liStayPoint}
F. Li, J. Xia, Z. Huang, X. Li, and Q. Li,
``Predicting Personal Next Location Based on Stay Point Feature Extraction,''
\emph{Geomatics and Information Science of Wuhan University}, vol. 45, no. 12, pp. 1970--1980, 2020.

\bibitem{maoComplexNetwork}
S. Mao and F. Xiao,
``Time Series Forecasting Based on Complex Network Analysis,''
\emph{IEEE Access}, vol. 7, pp. 40220--40229, 2019.

\bibitem{maoVisibilityAttention}
S. Mao and X.-J. Zeng,
``Learning Visibility Attention Graph Representation for Time Series Forecasting,''
in \emph{Proceedings of the 32nd ACM International Conference on Information and Knowledge Management}, Birmingham, United Kingdom, 2023, pp. 4180--4184.

\bibitem{b16}
H. Wu and X. Luo,
``Instance-Frequency-Weighted Regularized, Nonnegative and Adaptive Latent Factorization of Tensors for Dynamic QoS Analysis,''
in \emph{Proceedings of the IEEE International Conference on Web Services}, Chicago, IL, USA, 2021, pp. 560--568.

\bibitem{b17}
H. Wu and J. Mi,
``A Cauchy Loss-Incorporated Nonnegative Latent Factorization of Tensors Model for Spatiotemporal Traffic Data Recovery,''
\emph{Neurocomputing}, vol. 626, Art. no. 129575, 2025.

\bibitem{b19}
X. Luo, H. Wu, H. Yuan, and M. Zhou,
``Temporal Pattern-Aware QoS Prediction via Biased Non-Negative Latent Factorization of Tensors,''
\emph{IEEE Transactions on Cybernetics}, vol. 50, no. 5, pp. 1798--1809, 2020.

\bibitem{wuHyper}
H. Wu, L. Yang, and Z. Zhang,
``Latent Factorization of Tensors in Hyperbolic Space for Spatiotemporal Traffic Data Imputation,''
\emph{IEEE/CAA Journal of Automatica Sinica}, vol. 13, no. 8, pp. 1991--1993, 2026.

\bibitem{ref6supp}
X. Xu, M. Lin, Z. Xu, and X. Luo,
``A Sampling-Neighborhood-Regularized Latent Factorization of Tensor for Dynamic QoS Estimation,''
\emph{IEEE Transactions on Network and Service Management}, vol. 23, pp. 1707--1722, 2026.

\bibitem{ref69supp}
Q. Liu, L. Wang, B. Yang, and H. Wu,
``A Fast Latent Factorization of Tensors Model for Imputation of Missing Value in Water Quality Data,''
in \emph{Proceedings of the 5th IEEE International Conference on Human-Machine Systems}, Abu Dhabi, United Arab Emirates, 2025, pp. 247--250.

\bibitem{b21}
H. Wu, X. Luo, and M. C. Zhou,
``Advancing Non-Negative Latent Factorization of Tensors with Diversified Regularization Schemes,''
\emph{IEEE Transactions on Services Computing}, vol. 15, no. 3, pp. 1334--1344, 2022.

\bibitem{b22}
H. Wu, Y. Qiao, and X. Luo,
``A Fine-Grained Regularization Scheme for Non-Negative Latent Factorization of High-Dimensional and Incomplete Tensors,''
\emph{IEEE Transactions on Services Computing}, vol. 17, no. 6, pp. 3006--3021, 2024.

\bibitem{b23}
H. Wu, Q. Wang, A. Zeng, and X. Luo,
``A Fuzzy Nesterov-Accelerated Nonnegative Latent Factorization of Tensors Model for Efficient Representation of Dynamic Directed Graph,''
\emph{IEEE Transactions on Fuzzy Systems}, vol. 34, no. 11, pp. 3730--3744, 2026.

\bibitem{b24}
H. Wu, X. Luo, and X. Gao,
``Temporal Relations-Aware Nonnegative Latent Factorization of Tensors for Dynamic Directed Graph Representation,''
\emph{IEEE Transactions on Systems, Man, and Cybernetics: Systems}, vol. 56, no. 9, pp. 5318--5331, 2026.

\bibitem{b25}
P. Tang, T. Ruan, H. Wu, and X. Luo,
``Temporal Pattern-Aware QoS Prediction by Biased Non-Negative Tucker Factorization of Tensors,''
\emph{Neurocomputing}, vol. 582, Art. no. 127447, 2024.

\bibitem{b26}
H. Wu, Q. Wang, X. Luo, and Z. Wang,
``Learning Accurate Representation to Nonstandard Tensors via a Mode-Aware Tucker Network,''
\emph{IEEE Transactions on Knowledge and Data Engineering}, vol. 37, no. 12, pp. 7272--7285, 2025.

\bibitem{ref39supp}
J. Mi, H. Wu, W. Li, and X. Luo,
``Spatio-Temporal Traffic Data Recovery Via Latent Factorization of Tensors Based on Tucker Decomposition,''
in \emph{Proceedings of the IEEE International Conference on Systems, Man, and Cybernetics}, Honolulu, HI, USA, 2023, pp. 1512--1517.

\bibitem{b27}
Q. Wang, H. Wu, and X. Luo,
``A Convolution Bias-Incorporated Nonnegative Latent Factorization of Tensors Model for Accurate Representation Learning to Dynamic Directed Graphs,''
\emph{IEEE Transactions on Systems, Man, and Cybernetics: Systems}, vol. 55, no. 12, pp. 8902--8914, 2025.

\bibitem{ref89supp}
X. Liao, Q. Wang, Y. He, P. Tang, J. Woodcock, and X. Luo,
``Nonlinear Tensor Factorization for Intelligent Systems: A Survey of Methodologies and Applications,''
\emph{IEEE Transactions on Systems, Man, and Cybernetics: Systems}, advance online publication, 2026, doi: \href{https://doi.org/10.1109/TSMC.2026.3748455}{10.1109/TSMC.2026.3748455}.

\bibitem{ref18supp}
X. Xu, M. Lin, Z. Xu, and X. Luo,
``Attention-Mechanism-Based Neural Latent-Factorization-of-Tensors Model,''
\emph{ACM Transactions on Knowledge Discovery from Data}, vol. 19, no. 4, pp. 1--27, 2025.

\bibitem{ref72supp}
Y. Xian and H. Wu,
``Spatiotemporal Self-Attention-Based Tensor Neural Network for Incomplete Traffic Data Imputation,''
in \emph{Proceedings of the IEEE International Conference on Systems, Man, and Cybernetics}, Vienna, Austria, 2025, pp. 2506--2511.

\bibitem{ref90supp}
P. Tang, Y. Hou, and X. Luo,
``MPSANT: A Novel Multi-Projection Self-Attending Neural Tucker Factorization Model for High-Dimensional and Incomplete Data Representation Learning,''
\emph{Information Fusion}, vol. 135, Art. no. 104449, 2026.

\bibitem{b28}
X. Luo, H. Wu, and Z. Li,
``NeuLFT: A Novel Approach to Nonlinear Canonical Polyadic Decomposition on High-Dimensional Incomplete Tensors,''
\emph{IEEE Transactions on Knowledge and Data Engineering}, vol. 35, no. 6, pp. 6148--6166, 2023.

\bibitem{b29}
H. Liu, Y. Li, M. Tsang, and Y. Liu,
``CoSTCo: A Neural Tensor Completion Model for Sparse Tensors,''
in \emph{Proceedings of the 25th ACM SIGKDD International Conference on Knowledge Discovery and Data Mining}, Anchorage, AK, USA, 2019, pp. 324--334.

\bibitem{b30}
T. Liao, J. Yang, C. Chen, and Z. Zheng,
``A Neural Tensor Decomposition Model for High-Order Sparse Data Recovery,''
\emph{Information Sciences}, vol. 658, Art. no. 120024, 2024.

\bibitem{b31}
X. Liao, H. Wu, and X. Luo,
``A Novel Tensor Causal Convolution Network Model for Highly-Accurate Representation to Spatio-Temporal Data,''
\emph{IEEE Transactions on Automation Science and Engineering}, vol. 22, pp. 19525--19537, 2025.

\bibitem{b32}
D. Ahn, U. S. Saini, E. E. Papalexakis, and A. Payani,
``Neural Additive Tensor Decomposition for Sparse Tensors,''
in \emph{Proceedings of the 33rd ACM International Conference on Information and Knowledge Management}, Boise, ID, USA, 2024, pp. 14--23.

\bibitem{chenAptwd}
J. Chen, Q. Wang, and H. Wu,
``An Adaptive PID-Guided Tensor Wheel Decomposition Model for Dynamic Weighted Network Representation,''
\emph{Neurocomputing}, vol. 656, Art. no. 131490, 2025.

\bibitem{ref33supp}
M. Chen, C. He, and X. Luo,
``MNL: A Highly-Efficient Model for Large-Scale Dynamic Weighted Directed Network Representation,''
\emph{IEEE Transactions on Big Data}, vol. 9, no. 3, pp. 889--903, 2023.

\bibitem{zengFinl}
A. Zeng and H. Wu,
``A Fast and Inherently Nonnegative Latent Factorization of Tensors Model for Dynamic Directed Network Representation,''
in \emph{Proceedings of the 27th International Conference on Computer Supported Cooperative Work in Design}, Tianjin, China, 2024, pp. 2955--2960.

\bibitem{ref67supp}
H. Wu, Y. Xia, and C. Zhou,
``E-Swish Regularized Nonnegative Latent Factorization of Tensors for Dynamic Network Link Prediction,''
in \emph{Proceedings of the IEEE International Conference on Data Mining Workshops}, Shanghai, China, 2023, pp. 440--444.

\bibitem{neutucf}
P. Tang and X. Luo,
``Neural Tucker Factorization,''
\emph{IEEE/CAA Journal of Automatica Sinica}, vol. 12, no. 2, pp. 475--477, 2025.

\bibitem{chenMomentum}
M. Chen and H. Wu,
``Efficient Representation to Dynamic QoS Data via Momentum-Incorporated Biased Nonnegative and Adaptive Latent Factorization of Tensors,''
in \emph{Proceedings of the International Conference on Cyber-Physical Social Intelligence}, Beijing, China, 2021, pp. 1--6.

\bibitem{wuBattery}
H. Wu, J. Hou, X. Bao, N. Zeng, X. Luo, and Z. Wang,
``State-of-Health Prediction of Lithium-Ion Power Batteries via Incomplete Tensor Representation Learning,''
(in Chinese), \emph{Scientia Sinica Technologica}, vol. 56, no. 3, pp. 697--708, 2026.

\bibitem{ref21supp}
X. Xu, M. Lin, X. Luo, and Z. Xu,
``An Adaptively Bias-Extended Non-Negative Latent Factorization of Tensors Model for Accurately Representing the Dynamic QoS Data,''
\emph{IEEE Transactions on Services Computing}, vol. 18, no. 2, pp. 603--617, 2025.

\bibitem{ref62supp}
Q. Wang, X. Liao, and H. Wu,
``Biased Block Term Tensor Decomposition for Temporal Pattern-Aware QoS Prediction,''
\emph{International Journal of Pattern Recognition and Artificial Intelligence}, vol. 39, no. 2, Art. no. 2550001, 2025.

\bibitem{ref66supp}
X. Xu, M. Lin, W. Li, J. Zhang, and H. Wu,
``Time-Varying QoS Estimation via Non-Negative Latent Factorization of Tensors with Extended Linear Biases,''
in \emph{Proceedings of the IEEE International Conference on Big Data}, Sorrento, Italy, 2023, pp. 86--95.

\bibitem{liuHpcsf}
G. Liu and H. Wu,
``HP-CSF: An GPU Optimization Method for CP Decomposition of Incomplete Tensors,''
in \emph{Network and Parallel Computing (NPC 2024)}, LNCS, vol. 15527, Springer, 2025, pp. 77--90.

\bibitem{heSurvey}
Y. He, H. Wu, W. Liu, and X. Luo,
``A Survey of Latent Factorization of Tensor-Based Model Compression: Algorithms, Toolboxes and Future Directions,''
\emph{Neurocomputing}, vol. 682, Art. no. 133455, 2026.

\bibitem{ref75supp}
Q. Wang and H. Wu,
``An Extended Canonical Polyadic-Based Tensor Network for Dynamic QoS Prediction,''
in \emph{Proceedings of the 21st International Conference on Networking, Sensing and Control}, Hangzhou, China, 2024, pp. 1--6.

\bibitem{ref28supp}
M. Chen, R. Wang, Y. Qiao, and X. Luo,
``A Generalized Nesterov'S Accelerated Gradient-Incorporated Non-Negative Latent-Factorization-of-Tensors Model for Efficient Representation to Dynamic QoS Data,''
\emph{IEEE Transactions on Emerging Topics in Computational Intelligence}, vol. 8, no. 3, pp. 2386--2400, 2024.

\bibitem{ref91supp}
Q. Wang, M. Chen, M. Shang, and X. Luo,
``A Momentum-Incorporated Latent Factorization of Tensors Model for Temporal-Aware QoS Missing Data Prediction,''
\emph{Neurocomputing}, vol. 367, pp. 299--307, 2019.

\bibitem{zhangPlft}
C. Zhang, X. Liao, and H. Wu,
``A Prediction-Sampling-Based Latent Factorization of Tensors Model for Learning Accurate Representation to Academic Network,''
in \emph{Proceedings of the International Joint Conference on Neural Networks}, Rome, Italy, 2025, pp. 1--8.

\bibitem{ref10supp}
W. Li, M. Lin, X. Xu, L. Lin, Z. Xu, and X. Luo,
``Neural Nonnegative Latent Factorization of Tensors Model With Acceleration and Unconstraint,''
\emph{IEEE Transactions on Systems, Man, and Cybernetics: Systems}, vol. 56, no. 1, pp. 164--178, 2026.

\bibitem{ref86supp}
X. Liao, P. Tang, Q. Wang, and X. Luo,
``A Novel Contextual Contrastive Tensor Attention Encapsulation Network for Dynamic QoS Representation Learning,''
\emph{IEEE Transactions on Services Computing}, 2026, doi: \href{https://doi.org/10.1109/TSC.2026.3752866}{10.1109/TSC.2026.3752866}.

\bibitem{ref37supp}
D. Wu, P. Zhang, Y. He, and X. Luo,
``A Double-Space and Double-Norm Ensembled Latent Factor Model for Highly Accurate Web Service QoS Prediction,''
\emph{IEEE Transactions on Services Computing}, vol. 16, no. 2, pp. 802--814, 2023.

\bibitem{ref83supp}
D. Wu, M. Shang, X. Luo, and Z. Wang,
``An $L_1$- and $L_2$-Norm-Oriented Latent Factor Model for Recommender Systems,''
\emph{IEEE Transactions on Neural Networks and Learning Systems}, vol. 33, no. 10, pp. 5775--5788, 2022.

\bibitem{ref88supp}
X. Xu, M. Lin, J. Xie, Z. Lin, and X. Luo,
``A Novel Approach to Latent-Factorization-of-Tensors With Biases and Elastic-Net Regularization,''
\emph{IEEE Transactions on Systems, Man, and Cybernetics: Systems}, vol. 56, no. 12, pp. 8576--8589, 2026.

\bibitem{ref92supp}
D. Wu and X. Luo,
``Robust Latent Factor Analysis for Precise Representation of High-Dimensional and Sparse Data,''
\emph{IEEE/CAA Journal of Automatica Sinica}, vol. 8, no. 4, pp. 796--805, 2021.

\bibitem{b33}
X. Luo, M. Zhou, M. Shang, S. Li, and Y. Xia,
``A Novel Approach to Extracting Non-Negative Latent Factors from Non-Negative Big Sparse Matrices,''
\emph{IEEE Access}, vol. 4, pp. 2649--2655, 2016.

\bibitem{b34}
X. Luo, M. Chen, H. Wu, Z. Liu, H. Yuan, and M. C. Zhou,
``Adjusting Learning Depth in Nonnegative Latent Factorization of Tensors for Accurately Modeling Temporal Patterns in Dynamic QoS Data,''
\emph{IEEE Transactions on Automation Science and Engineering}, vol. 18, no. 4, pp. 2142--2155, 2021.

\bibitem{b35}
X. Luo, Y. Yuan, S. Chen, N. Zeng, and Z. Wang,
``Position-Transitional Particle Swarm Optimization-Incorporated Latent Factor Analysis,''
\emph{IEEE Transactions on Knowledge and Data Engineering}, vol. 34, no. 8, pp. 3958--3970, 2022.

\bibitem{wangNilm}
Y. Wang, T. Xie, and H. Wu,
``Non-Intrusive Load Monitoring Missing Data Recovery via Nonlinear PID-Incorporated Latent Factorization of Tensors,''
in \emph{Proceedings of the International Joint Conference on Neural Networks}, Rome, Italy, 2025, pp. 1--8.

\bibitem{ref9supp}
Y. Yuan, S. Wang, H. Zhou, L. Wang, and X. Luo,
``A Novel Approach to Temporal QoS Estimation via Extended Kalman Filter-Incorporated Latent Feature Analysis,''
\emph{IEEE Transactions on Services Computing}, vol. 19, no. 4, pp. 2634--2645, 2026.

\bibitem{ref45supp}
D. Wu, Q. He, X. Luo, M. Shang, Y. He, and G. Wang,
``A Posterior-Neighborhood-Regularized Latent Factor Model for Highly Accurate Web Service QoS Prediction,''
\emph{IEEE Transactions on Services Computing}, vol. 15, no. 2, pp. 793--805, 2022.

\bibitem{ref44supp}
D. Wu, X. Luo, M. Shang, Y. He, G. Wang, and X. Wu,
``A Data-Characteristic-Aware Latent Factor Model for Web Services QoS Prediction,''
\emph{IEEE Transactions on Knowledge and Data Engineering}, vol. 34, no. 6, pp. 2525--2538, 2022.

\bibitem{ref1supp}
X. Luo, F. Bi, and T. He,
``Spatiotemporal Graph Neural Network-Incorporated Latent Factorization of Tensors for Dynamic QoS Estimation,''
\emph{IEEE/CAA Journal of Automatica Sinica}, vol. 13, no. 7, pp. 1642--1656, 2026.

\bibitem{ref24supp}
M. Han, L. Wang, Y. Yuan, and X. Luo,
``SGD-DyG: Self-Reliant Global Dependency Apprehending on Dynamic Graphs,''
in \emph{Proceedings of the 31st ACM SIGKDD Conference on Knowledge Discovery and Data Mining, Volume 2}, Toronto, Canada, 2025, pp. 802--813.

\bibitem{ref87supp}
D. Wu, C. Yu, Y. He, and X. Luo,
``A Novel Spatiotemporally-Regularized Latent Factorization of Tensors Model for Learning Accurate Dynamics from Temporal Sensing Networks,''
\emph{IEEE Transactions on Networking}, 2026, doi: \href{https://doi.org/10.1109/TON.2026.3731274}{10.1109/TON.2026.3731274}.

\end{thebibliography}
\end{document}